\documentclass[10pt,twocolumn,letterpaper]{article}

\usepackage{cvpr}              
\definecolor{cvprblue}{rgb}{0.21,0.49,0.74}
\usepackage[pagebackref,breaklinks,colorlinks,allcolors=cvprblue]{hyperref}

\def\paperID{*****} 
\def\confName{CVPR}
\def\confYear{2026}

\title{Do XAI Metrics Agree in Digital Pathology? A Cross-Dataset Study of Explainer Evaluation in Clinically Relevant Histology Models}

\author{Aishwarya Budhkar\\
Indiana University Bloomington\\
Bloomington, IN, USA\\
{\tt\small abudhkar@iu.edu}
\and
Trishita Dhara\\
Upper Hand\\
Indianapolis, IN, USA\\
{\tt\small trishitadhara123@gmail.com}
}

\begin{document}
\maketitle
\begin{abstract}
With recent advancements in deep learning, medical image analysis has increasingly adopted complex deep learning models whose black-box nature limits their large-scale clinical adoption. Although several explainable artificial intelligence (XAI) methods and evaluation methods have been proposed, it remains unclear whether these widely used metrics provide consistent conclusions across different explainers and model families. In this paper, we present a cross-dataset comparison of four commonly used XAI metrics: faithfulness, robustness, fidelity, and sanity on histology classification models based on convolutional neural network (CNN) and modern foundation backbones. We evaluate Integrated Gradients and Grad-CAM on CNNs and Integrated Gradients, Grad-CAM, Gradient Attention Rollout, and ViTShapley on foundation models across three datasets to quantify agreement across datasets and backbones. Our results show that no explainer consistently performs best across three datasets. Grad-CAM is often a strong default, especially on CNNs and sanity checks, whereas Gradient Attention Rollout and ViTShapley are favored on foundation models. These results demonstrate that commonly used XAI metrics do not yield a stable explainer ranking for histology models, highlighting the need for architecture-aware, dataset and application relevant, and multi-metric evaluation in computational pathology.
\end{abstract}    

\section{Introduction}

The recent surge in the use of artificial intelligence (AI) algorithms has been observed in several domains including finance, automobile, defense, and healthcare, where the impact of a wrong outcome is huge, affecting human lives adversely \cite{antoniadi2021xai}. The increase in adoption of AI methods is largely attributed to their remarkable performance due to both hardware improvements as well as complex modeling techniques such as Deep Neural Network (DNN), Convolutional Neural Network (CNN), and Graph Neural Network (GNN) models \cite{antoniadi2021xai}. Computational pathology has rapidly advanced with deep learning models achieving high performance in histology classification \cite{khan2025foundation}. Traditionally, researchers have used ImageNet-pretrained models for feature extraction in whole slide image classification, however those features are not optimal for histology images since they are trained on natural images \cite{breen2025ovarian} and hence, foundation models trained on whole slide images are now widely used for histopathology problems \cite{breen2025ovarian, chen2024foundation}. With increasing model complexity, it gets difficult to understand how the model makes decisions and such models are considered black box models \cite{patricio2023explainable, tjoa2021xai}. Several issues have been raised due to the complex architecture of AI models such as user data privacy, security, biased decisions as well as user trust in outcomes decided solely using AI models \cite{markus2021trustworthy, mohseni2021framework}. Thus, to enhance the real-world adoption of AI methods, there is a common interest among researchers to develop methods that can explain model decisions \cite{antoniadi2021xai, budhkar2025bioinformatics, velden2022medical}.

In medical imaging, post-hoc explainable AI methods are commonly used to visualize feature attributions highlighting regions from the input image that are important for the model’s prediction \cite{jin2022evaluating}. Although such visualizations provide qualitative evidence, it is subjective and difficult to standardize. Quantitative metrics revealed that qualitative explanations were not consistent, repeatable and in alignment with clinical factors \cite{graziani2021cnn}. Several algorithms have been used to explain model predictions in medical imaging such as \cite{mahendran2016salient, selvaraju2017gradcam, simonyan2014saliency}, but their applicability and usefulness for medical imaging tasks is unclear \cite{jin2022evaluating}. Evaluation methods are essential to ensure explanations are of high quality and discover any hidden biases or disparities in explanations \cite{jin2022evaluating}. While XAI research focuses on elucidating model decisions to enhance user trust, different stakeholders have diverse needs and require tailored explanations \cite{mohseni2021framework, velden2022medical}. Thus, there is a requirement of specially designed evaluation methods that satisfy such diverse user needs.

Despite the widespread adoption of post-hoc XAI methods, it is unclear whether they provide consistent conclusions when applied to different histology models and explainer methods. Different model families can achieve similar accuracy while relying on different visual evidence or representations. Moreover, explainers may behave differently across CNNs and pretrained histology backbones, making conclusions sensitive to underlying models and datasets. In this work, we present a cross-dataset comparison to analyze whether commonly used XAI evaluation metrics agree across multiple explainers and CNN and foundation backbones for histology classification tasks. We chose commonly used representative explainers to compute faithfulness, fidelity, robustness, and sanity metrics. We evaluate them across three widely used histopathology datasets: PCam \cite{veeling2018rotation}, PathMNIST \cite{yang2023medmnist}, and BloodMNIST \cite{yang2023medmnist}, and CNN and foundation model backbones: ResNet \cite{he2016resnet}, EfficientNet \cite{tan2019efficientnet}, UNI2-h \cite{chen2024foundation} and Virchow \cite{vorontsov2024foundation}. We check how explainer rankings and metric conclusions differ across datasets and backbones and analyze whether different metrics agree in their assessment of explanation quality. By analyzing metric sensitivity and cross-model variability, we aim to support more reproducible and interpretable claims about explanation quality in computational pathology. Our unique contributions are:
\begin{itemize}
\item A cross-dataset and cross-backbone evaluation of XAI metrics on three datasets and CNN and foundation pathology backbones.
\item A multi-explainer comparison including Integrated Gradients (IG) \cite{sundararajan2017integrated},  Grad-CAM \cite{selvaraju2017gradcam}, Gradient Attention rollout \cite{chefer2021transformer,abnar2020attention}, and ViTShapley \cite{covert2022shapley} under a consistent experimental protocol.
\item A joint analysis of metric agreement and explainer ranking stability across datasets and backbones providing guidance for reporting and interpreting XAI evaluations in histology classification.
\end{itemize}

\section{Related Work}

Post-hoc XAI methods are widely used to enhance trust in model predictions. For example, saliency maps are used to highlight relevant image regions used by CNN model to detect esophagus cancer \cite{desouza2021barrett}. Grad-CAM is used to highlight important regions from histopathology images used by the model to classify cancer types \cite{civit2022lung, shovon2023her2}. Qualitative analysis use human feedback while quantitative analysis use different quantitative measures to analyze the explanations \cite{giuste2023xai_pandemics}. Quantitative metrics such as perturbation-based faithfulness evaluations, robustness under input transformations, and sanity checks are widely used \cite{nielsen2023evalattai}. These aim to detect whether explanations meaningfully depend on learned model parameters.

Several studies have revealed limitations of explainable AI (XAI) methods. LIME \cite{ribeiro2016lime} and SHAP \cite{lundberg2017shap} have been shown to be prone to adversarial attacks \cite{dai2022fairness, graziani2021cnn, slack2020fooling}. The explanations provided by Grad-CAM \cite{selvaraju2017gradcam} and Grad-CAM++ \cite{chattopadhay2018gradcampp} have been shown to be similar for a trained CNN model and a randomly initialized model in medical imaging tasks \cite{graziani2021cnn}. Post-hoc XAI techniques relying on input perturbations have been shown to hide biases in trained models \cite{slack2020fooling}. Prior works have demonstrated that different explainer families can generate qualitatively plausible but quantitatively inconsistent explanations indicating that qualitative analysis may not be sufficient  \cite{graziani2021cnn, slack2020fooling}.

A structured benchmark is presented in \cite{houssein2025explainable} to evaluate explainability methods including clinical relevance, fidelity, interpretability, robustness, and ethical compliance. The authors recognize the lack of standardized evaluation metrics limiting wide-spread adoption of XAI in medical imaging. Modality-aware evaluation design is recommended in \cite{dagnaw2025xai_biomedical_survey}. A new explainability metric, Evaluating Attributions by Adding Incrementally (EvalAttAI) is proposed in \cite{nielsen2023evalattai} for evaluating faithfulness of attribution-based explanations.

Our work complements existing studies by focusing on metric agreement for histology classification problems. We provide a cross-dataset benchmark and evaluate representative explainers across CNN and pathology foundation backbones. This design enables a direct assessment of stability of explainer rankings in different settings. By comparing how quantitative metrics rank among model backbones and datasets, we aim to clarify whether commonly used XAI metrics provide consistent explanations for histology models.

\section{Methods}

\subsection{Dataset Description}

We utilized three publicly available datasets: PatchCamelyon (PCam), PathMNIST, and BloodMNIST. BloodMNIST consists of blood cell images of size $28 \times 28$ with 8 classes. PathMNIST consists of histology images of size $28 \times 28$ for colorectal histopathology classification with 9 classes. PCam consists of histology images for a binary lymph-node metastasis classification task with images of size $96 \times 96$. We used the official train, validation, and test splits provided with each dataset and resized all images to $224 \times 224$ for model input. For training images, we performed augmentations such as random horizontal and vertical flips and mild color jitter with brightness, contrast, and saturation $0.05$ and hue $0.01$. For preprocessing the validation and test images, only resizing was applied.

\subsection{Model Implementation Details}

We compared two CNN baselines, ResNet-18 and EfficientNet-B0, and two histology-pretrained foundation models with Vision Transformer (ViT) backbones, UNI2-h and Virchow. We initialized CNN baselines with ImageNet-1k pre-trained weights and fine-tuned end-to-end with final classification layers replaced to match dataset labels. UNI2-h and Virchow were initialized using pretrained public checkpoints and their weights are frozen. A linear classifier head was attached for training. All models were trained with the Adam optimizer, learning rate of $3 \times 10^{-4}$, weight decay of $1 \times 10^{-4}$, and batch size of 64 for 6 epochs. The best checkpoint was selected using validation accuracy and evaluated on test split. The model is trained by minimizing cross-entropy loss. Predictive performance is summarized using accuracy, F1 score, and AUROC. We report macro one-vs-rest AUROC for multiclass classification. All reported quantitative results are summarized across three random seeds (0, 1, 2), and mean values are used in the main paper.

\subsection{XAI Methods and Evaluation Metrics}

We evaluated architecture specific explainers for each model family. For ResNet-18 and EfficientNet-B0, we used Integrated Gradients (IG) and Grad-CAM. For UNI2-h and Virchow, we used IG, Grad-CAM, Gradient Attention Rollout, and ViTShapley. Let $f_{\theta}(x) : \mathbb{R}^{H \times W \times C} \rightarrow \mathbb{R}^{K}$ denote a classifier that maps an input image $x$ to class logits $f_{\theta}(x)$, where $K$ is the number of classes. Explanations are generated for the predicted class $t = \arg\max_c f_{\theta}(x)_c$ where $t$ denotes the target class.

IG assigns an importance score to each input dimension by integrating gradients along the straight-line path from a baseline $x'$ to the input $x$. We use gaussian blur baseline for IG. IG is computed as:
\[
IG_j(x) = (x_j - x'_j) \int_{0}^{1} \frac{\partial f_{\theta}(x' + \alpha (x - x'))_t}{\partial x_j} d\alpha
\]

For CNNs, Grad-CAM is computed from a target feature map $A \in \mathbb{R}^{C \times h \times w}$. Channel weights are obtained by spatially averaging the gradients of the target score and class activation maps are computed as:
\[
\alpha_k = \frac{1}{hw} \sum_{u,v} \frac{\partial f_t(x)}{\partial A_{uv}^k}, 
\quad
L_{\text{Grad-CAM}} = \text{ReLU}\left(\sum_k \alpha_k A^k\right)
\]

For ResNet-18, the default target layer is the final residual block in layer 4 and for EfficientNet-B0, it is the last stage in features.

For ViT models, a token-based Grad-CAM variant is used. Let $Z \in \mathbb{R}^{N \times d}$ denote the token embeddings from the final transformer block, where $N$ is the number of tokens and $d$ is the embedding dimension. The gradient is averaged across tokens to obtain channel weights, a token-level class activation score is computed, and the resulting patch scores are reshaped after removing prefix tokens and are up sampled to the image resolution to get the explanation saliency map.

Gradient attention rollout is computed by recursively composing attention matrices across transformer layers after gradient weighting and residual normalization and using the final CLS-to-patch rollout as the explanation saliency map. Let $A^l \in \mathbb{R}^{N \times N}$ denote the attention matrix at transformer block $l$. In the gradient weighted attention rollout, attention is weighted by the gradient of the target score and negative values are suppressed as follows:
\[
\tilde{A}^l = \text{mean}_h \left( \text{ReLU}\left(A_{l,h} \odot \frac{\partial f_\theta(x)_t}{\partial A^{l,h}}\right) \right)
\]
where $h$ denotes attention head. Residual connections are added and rows are normalized and rollout is computed recursively as:
\[
\hat{A}^l = \text{Norm}(\tilde{A}^l + I), \qquad
R^l = \hat{A}^l R^{l-1}, \qquad
R^0 = I
\]
where $I$ is the identity matrix used to model residual connections.

The final explanation heatmap is computed using rollout matrix, reshaped to the patch grid and up sampled to the input resolution.

ViTShapley uses a learned surrogate explainer $g$ operating on patch tokens. Let $z_i \in \mathbb{R}^{d}$ be the embedding of patch $i$. The explainer predicts the class-wise patch attributions $\phi_i = g_\psi(z_i)$, using a multi-layer perceptron (MLP) model. Shapley regression over masked patch subsets is used for training. Let $S$ denote a subset of visible patches and let $x_S$ be the masked image that keeps only patches in $S$. Let $x_{blk}$ be the black baseline image. The explainer is trained so that the sum of predicted attributions over visible patches approximates the score difference:
\[
\sum_{i \in S} \phi_i \approx f_\theta(x_S)_t - f_\theta(x_{\text{blk}})_t
\]

Training loss is computed as:
\[
L_{VS} =
\left(
\sum_{i \in S} \phi_i - (f_\theta(x_S)_t - f_\theta(x_{\text{blk}})_t)
\right)^2
+ \lambda \|\phi\|_2^2
\]
For visualization, the patch-level scores are reshaped to the patch grid and up sampled to full image resolution.

\subsection{Evaluation Protocol}

We used faithfulness, tile-occlusion agreement, robustness, and sanity metrics for explanation evaluation. Explainability methods were evaluated on a fixed stratified subset of 300 test images per dataset for faithfulness, tile-occlusion agreement, robustness, and 50 images for sanity checks to reduce computational complexity. The images are first sampled using stratified sampling and then the same sample set is reused across all explainers and models for fair comparison.

Faithfulness is measured with insertion and deletion curves using the predicted-class probability as the target score. Faithfulness evaluates whether the pixels identified as important by the explainer are truly driving the model’s prediction. For insertion, a blurred image is initially used, and progressively top-ranked pixels are added to check how the model’s predicted class probability changes. For deletion, top-ranked pixels are progressively removed while checking how model’s predicted class probability changes. Explanations are more faithful when deleting important pixels causes probability to drop quickly and inserting them causes it to rise fast. Let $R \in \mathbb{R}^{H \times W}$ denote the non-negative saliency ranking map. Pixels are sorted in decreasing order of $R$. Let $M_p$ be the mask covering top $p\%$ pixels, with $p \in \{0,5,\dots,45\}$. Using a blurred baseline image $x_{\text{base}}$, deletion and insertion perturbations are defined as:
\[
x_p^{del} = x \odot (1 - M_p) + x_{\text{base}} \odot M_p
\]
\[
x_p^{ins} = x_{\text{base}} \odot (1 - M_p) + x \odot M_p
\]
We use the predicted-class probability $s(x,t) = \text{softmax}(f_\theta(x))$ and report the area under the resulting score curves:
=
\[
AUC_{del} = \int s(x_p^{del}, t) \, dp,
\qquad
AUC_{ins} = \int s(x_p^{ins}, t) \, dp
\]
Tile occlusion agreement fidelity is measured by checking whether the explainer highlights the same regions that matter most for the model’s prediction. We split each image into a $7 \times 7$ grid of small tiles. For each tile $r_m$, tile importance is measured by summation of attribution values in the tile:
\[
a_m = \sum_{(u,v) \in r_m} R_{uv}
\]
Each tile is then occluded with a blurred baseline to produce $x_{occ}^m$, and the target score drop is measured as:
\[
d_m = s(x,t) - s(x_{occ}^m,t)
\]
Fidelity is reported as the rank correlation between the tile importance and the correlation drop when the tile is occluded:
\[
\text{Fidelity} = \rho_S(a,d)
\]
Higher correlation indicates that tiles assigned greater importance by the explainer cause a larger drop in predicted score when occluded.

Robustness evaluates whether explanations stay consistent under small changes to the input. It is evaluated by tracking change in explanations after transformations like horizontal flip, vertical flip, and mild color jitter which do not substantially alter the image content. Let $R(x)$ denote the explanation saliency map of the original image and $R(T(x))$ denote the saliency map after transformation $T$. For flips, the resulting explanation map is aligned to the original image coordinates before comparison. Robust explainers should produce similar results before and after the transformations. Robustness is measured using pixelwise Pearson correlation between normalized maps as:
\[
\text{Robustness}(x,T) = \text{corr}(\text{vec}(R(x)), \text{vec}(R(T(x))))
\]
where $R$ is the normalized saliency map and $\text{vec}(\cdot)$ denotes vectorization to flatten the $2D$ saliency map into a $1D$ vector. We report mean robustness over all images.

Sanity checks evaluate whether explanations depend on the model’s learned weights. First, a baseline explanation is computed using the trained model. Next, model parameters are progressively randomized starting from the classifier head to larger portions of the backbone. Explanations are recomputed after each randomization stage. A reliable model should provide different explanations after heavy randomization; otherwise the explainer may not be sensitive to the learned parameters. Let $R_0$ denote the normalized explanation saliency map from the trained model and $R_l$ denote the saliency map after randomization stage $l$. We progressively randomize the classifier head, then the last $25\%$ backbone blocks, then the last $50\%$, and finally the entire backbone.

Similarity is measured by pixelwise Pearson correlation as follows:
\[
\text{Sanity Similarity} = \text{corr}(\text{vec}(R_0), \text{vec}(R_l))
\]
Lower similarity after deeper randomization indicates greater sensitivity of the explainer to the learned weights rather than the model architecture. We report $1 - \text{Sanity Similarity}_{25\%}$ so higher values indicate better performance.

All reported explanation metric values in the figures and tables are mean values across the three evaluation seeds.

\section{Results}

\subsection{Predictive performance varies by dataset and backbone family}

Predictive performance across all datasets and backbones is summarized in \textbf{Table 1} as mean values across three random seeds. We observed that all backbones achieved strong performance, but the relative advantage of CNNs versus pathology foundation models was dataset dependent. 

\begin{table}[h]
\centering
\resizebox{0.5\textwidth}{!}{
\begin{tabular}{lllll}
\hline
Dataset & Backbone & Accuracy & F1 & AUROC \\
\hline
BloodMNIST & ResNet-18 & 0.961 & 0.958 & 0.998 \\
BloodMNIST & EfficientNet-B0 & 0.970 & 0.966 & 0.999 \\
BloodMNIST & UNI2-h & 0.869 & 0.847 & 0.984 \\
BloodMNIST & Virchow & 0.893 & 0.879 & 0.989 \\
PathMNIST & ResNet-18 & 0.986 & 0.986 & 1.000 \\
PathMNIST & EfficientNet-B0 & 0.996 & 0.996 & 1.000 \\
PathMNIST & UNI2-h & 0.997 & 0.997 & 1.000 \\
PathMNIST & Virchow & 0.997 & 0.997 & 1.000 \\
PCam & ResNet-18 & 0.871 & 0.857 & 0.960 \\
PCam & EfficientNet-B0 & 0.866 & 0.850 & 0.957 \\
PCam & UNI2-h & 0.951 & 0.949 & 0.989 \\
PCam & Virchow & 0.927 & 0.923 & 0.981 \\
\hline
\end{tabular}
}
\caption{Predictive performance of trained models across datasets and backbones. Values report mean test accuracy, F1, and AUROC across three random seeds (0, 1, 2).}
\end{table}

On BloodMNIST, the CNNs were strongest: EfficientNet-B0 achieved accuracy of 97\% and ResNet-18 achieved accuracy of 96.1\%, while UNI2-h and Virchow reached accuracy of 86.9\% and 89.3\% respectively. This demonstrates that for the blood-cell classification task, the end-to-end finetuned CNNs show better performance than frozen foundation backbones. BloodMNIST is compact cell morphology task where end-to-end finetuning was found more effective than frozen pathology foundation model embeddings which may preserve histology priors that are less relevant for the blood-cell morphology task. On PathMNIST, all models achieved high accuracy ranging from 98.6\% for ResNet-18 to 99.7\% for UNI2-h. This indicates that the underlying classification task is comparatively easy on the dataset which makes the XAI comparisons cleaner since model errors are less likely to dominate the explanation behavior. On PCam, the pathology foundation models demonstrated superior performance. UNI2-h achieved 95.1\% accuracy, Virchow reached 92.7\%, while ResNet-18 and EfficientNet-B0 achieved 87.1\% and 86.6\% accuracy respectively. Since UNI2-h and Virchow were pretrained on large pathology images, their superior performance is consistent with domain-matched pretraining.

We then examine whether explainer rankings remain consistent across datasets, backbones, and evaluation metrics, using mean metric values across three random seeds \textbf{(Figure 1)}.

\begin{figure}[h]
\centering
\includegraphics[width=\linewidth]{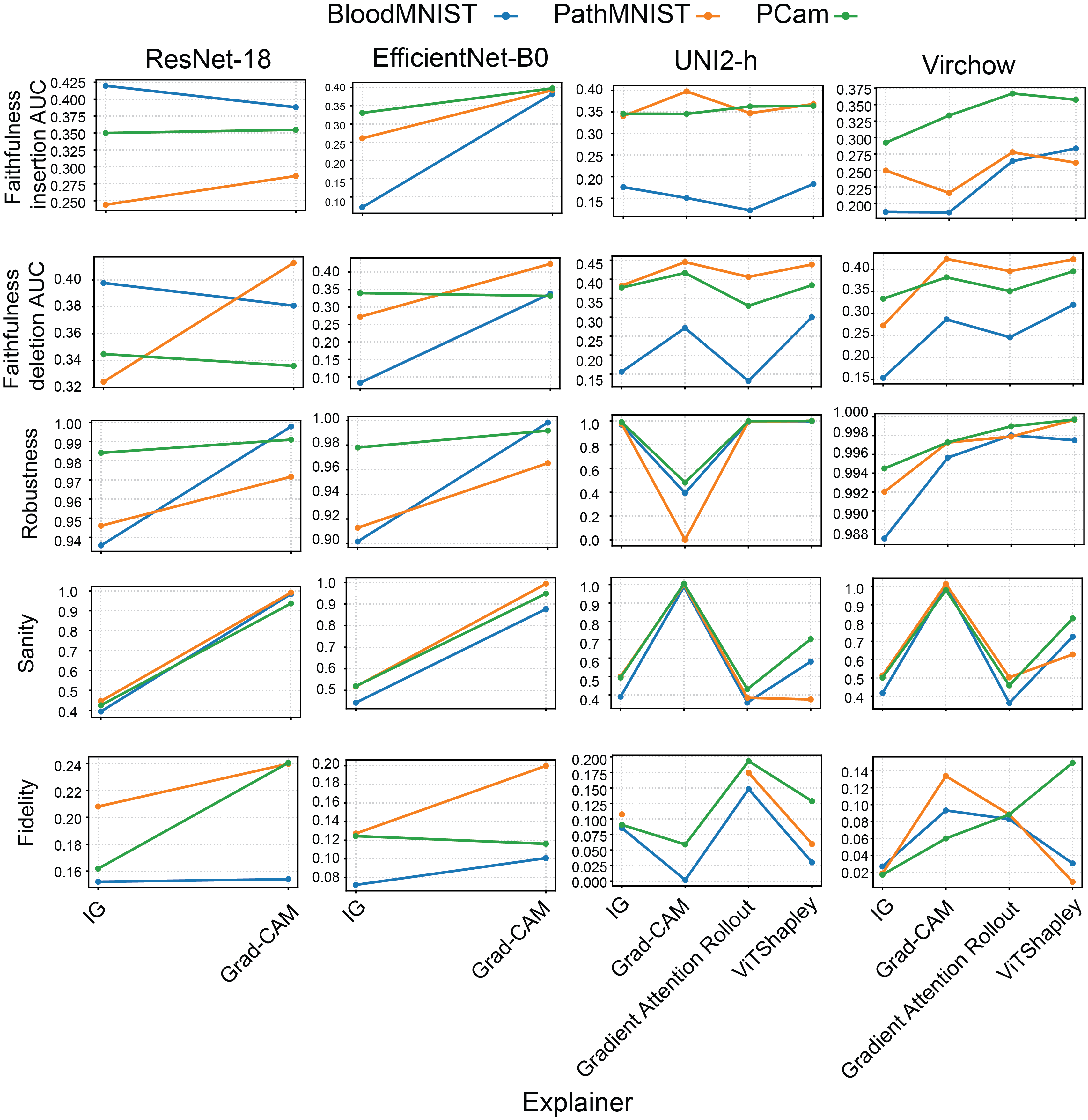}
\caption{Cross-dataset and cross-backbone comparison of XAI evaluation metrics. Rows show deletion faithfulness, insertion faithfulness, robustness, sanity, and fidelity metrics. Values are mean results across three random seeds (0, 1, 2).}
\end{figure}

\subsection{Metric agreement differs across datasets}

Cross-dataset variation of explainer performance is visualized in \textbf{Figure 1}. For PathMNIST the explainer rankings were comparatively stable, especially for CNNs. On both ResNet-18 and EfficientNet-B0, Grad-CAM showed superior performance. On the foundation models, Grad-CAM remained strong for deletion and sanity, while Gradient Attention Rollout and ViTShapley were competitive for insertion, fidelity, and robustness. For BloodMNIST, on  ResNet-18, IG was more faithful than Grad-CAM for both deletion and insertion (0.398 vs 0.381 and 0.421 vs 0.388), but Grad-CAM had better fidelity (0.154 vs 0.129), robustness (0.998 vs 0.997), and sanity (0.984 vs 0.384). On the foundation models, ViTShapley often led faithfulness, Gradient Attention Rollout or Grad-CAM performed better on fidelity, Gradient Attention Rollout or ViTShapley led robustness, and Grad-CAM consistently led sanity. This reveals a key insight in XAI evaluation: an attribution map can be strong at removing or restoring predictive evidence without being the most stable, weight sensitive or most aligned with tile occlusion scores. PCam was the most backbone-sensitive dataset. The pathology foundation models were clearly best classifiers, but explainer rankings varied. On UNI2-h, Grad-CAM dominated deletion faithfulness (0.416), ViTShapley led insertion (0.364) and robustness (1.0), and Gradient Attention Rollout led fidelity (0.193). On Virchow ViTShapley led deletion faithfulness (0.395), fidelity (0.149), and robustness (1.0), while Gradient Attention Rollout led insertion (0.367) and Grad-CAM dominated sanity (0.980). This demonstrated that even with the backbone family fixed, explainer rankings change for different evaluation metrics.

\subsection{Backbone family shapes explainer behavior}

\textbf{Figure 1} demonstrates that the backbone family strongly shaped explainer behavior. For CNNs, the ranking was relatively stable. Grad-CAM performed consistently better overall. On EfficientNet-B0 it outperformed IG on BloodMNIST and PathMNIST for faithfulness. On ResNet-18, for BloodMNIST, IG slightly outperformed Grad-CAM on faithfulness but not on other metrics. This suggests that for CNNs, Grad-CAM is not always the most locally faithful, but it is the most reliable all-round baseline. For UNI2-h, different explainers lead on different metrics on the same dataset. On BloodMNIST, ViTShapley performed best on deletion and insertion. Gradient Attention Rollout led fidelity, ViTShapley led robustness and Grad-CAM led sanity. For Virchow on PathMNIST, Grad-CAM led deletion, fidelity, and sanity while Gradient Attention Rollout led insertion and ViTShapley led robustness. CNN explainers such as Grad-CAM operate on spatial feature maps and produce smooth localization. Transformer backbones, by contrast, represent the image as tokens or patches, so explainers such as Gradient Attention Rollout and ViTShapley may align better with the underlying representation.

\subsection{Explainers exhibit distinct strengths across metrics}

Across all datasets, model and metric combinations, Grad-CAM performed best on the majority of metrics, making it a strong general-purpose baseline for this study. Since it generates explanations using spatial activations and class-specific gradients, it produces smooth, low-resolution maps that are stable, sensitive to learned parameters, and often visually coherent. ViTShapley was the second strongest on the foundation models. It is observed that ViTShapley performs better when the evaluation emphasizes patch-level predictive contribution or perturbation stability, rather than dependency on learned weights. The metric behavior is consistent with the metric design which is optimized to estimate additive patch relevance and not necessarily to produce visually smooth maps. Gradient Attention Rollout was most consistently competitive for transformer fidelity and also led in some insertion and robustness settings. Since rollout preserves token-graph structure of the transformer and therefore highlights multiple regions rather than one dominant region area which may align with tile-occlusion fidelity which rewards correspondence between attributed regions and performance drop after localized masking. IG ranked high for faithfulness especially on BloodMNIST and PCam. Since IG is computed by accumulating gradients along an interpolation path from a baseline to the input, which can capture fine local sensitivity well, but produces granular, less spatially stable maps. Thus, IG can be locally faithful but perform poorly on robustness, fidelity, or sanity.

Thus, Grad-CAM is the strongest general-purpose baseline, ViTShapley was often strongest for transformer faithfulness and robustness, Gradient Attention Rollout was most consistently competitive for transformer fidelity and also performed best for some insertion settings and IG is occasionally best for local faithfulness but not stable overall. The metric-specific winner pattern is summarized in \textbf{Table 2}.

\subsection{Summary of best performing explainers across settings}

\begin{table*}[!t]
\centering
\resizebox{\textwidth}{!}{
\begin{tabular}{lllllll}
\hline
Dataset & Backbone & Deletion & Insertion & Fidelity & Robustness & Sanity \\
\hline
BloodMNIST & ResNet-18 & IG 0.398 & IG 0.420 & Grad-CAM 0.154 & Grad-CAM 0.998 & Grad-CAM 0.984 \\
BloodMNIST & EfficientNet-B0 & Grad-CAM 0.338 & Grad-CAM 0.382 & Grad-CAM 0.101 & Grad-CAM 0.998 & Grad-CAM 0.877 \\
BloodMNIST & UNI2-h & ViTShapley 0.300 & ViTShapley 0.183 & Gradient Attention Rollout 0.148 & ViTShapley 0.997 & Grad-CAM 0.988 \\
BloodMNIST & Virchow & ViTShapley 0.319 & ViTShapley 0.284 & Grad-CAM 0.093 & Gradient Attention Rollout 0.998 & Grad-CAM 1.005 \\
PathMNIST & ResNet-18 & Grad-CAM 0.413 & Grad-CAM 0.287 & Grad-CAM 0.240 & Grad-CAM 0.972 & Grad-CAM 0.991 \\
PathMNIST & EfficientNet-B0 & Grad-CAM 0.424 & Grad-CAM 0.393 & Grad-CAM 0.200 & Grad-CAM 0.965 & Grad-CAM 0.994 \\
PathMNIST & UNI2-h & Grad-CAM 0.445 & Grad-CAM 0.397 & Gradient Attention Rollout 0.175 & ViTShapley 1.000 & Grad-CAM 1.000 \\
PathMNIST & Virchow & Grad-CAM 0.423 & Gradient Attention Rollout 0.278 & Grad-CAM 0.134 & ViTShapley 1.000 & Grad-CAM 1.014 \\
PCam & ResNet-18 & IG 0.345 & Grad-CAM 0.355 & Grad-CAM 0.241 & Grad-CAM 0.991 & Grad-CAM 0.937 \\
PCam & EfficientNet-B0 & IG 0.340 & Grad-CAM 0.397 & IG 0.124 & Grad-CAM 0.992 & Grad-CAM 0.948 \\
PCam & UNI2-h & Grad-CAM 0.416 & ViTShapley 0.364 & Gradient Attention Rollout 0.193 & ViTShapley 1.000 & Grad-CAM 1.005 \\
PCam & Virchow & ViTShapley 0.395 & Gradient Attention Rollout 0.367 & ViTShapley 0.149 & ViTShapley 1.000 & Grad-CAM 0.980 \\
\hline
\end{tabular}
}
\caption{Best explainer for each dataset, backbone, and metric combination based on mean values across three random seeds (0, 1, 2). Higher values are better for all reported metrics.}
\end{table*}

To summarize metric specific winner pattern, \textbf{Table 2} reports the best explainer for each dataset, backbone, and metric combination based on mean values across three random seeds. As shown in \textbf{Table 2}, the best explainer changes across metrics even within the same backbone and dataset. Thus, the commonly used XAI metrics do not provide a single stable ranking.

\subsection{Quantitative comparison reveals how different XAI metrics capture different aspects of explanation quality}

The quantitative analysis shows that different metrics prioritize different explainer behaviors. The metric disagreement is observed in \textbf{Figure 1} and is summarized in \textbf{Table 2}, both of which report mean values across three random seeds.

Faithfulness separated IG from Grad-CAM on CNNs and favored ViTShapley on foundation models. This suggests that deletion and insertion may reward explainers that are sensitive to locally predictive evidence, even if the explanations are noisy or visually coarse. Thus, the most faithful map is not necessarily the smoothest or most human readable. Fidelity favored Grad-CAM on CNNs and Gradient Attention Rollout on UNI2-h. This suggests that tile-occlusion fidelity is sensitive to whether an explainer distributed relevance over the image in a way that matches localized perturbation effects. Methods that assign importance to distributed regions may perform better on fidelity even if they are not strongest by deletion or insertion. For PathMNIST with UNI2-h, Grad-CAM fidelity was undefined after computation and was therefore excluded from direct comparison for that setting. Robustness rewarded stability under mild perturbations. On CNNs, Grad-CAM was consistently better due to its low-resolution maps being relatively insensitive to small input changes. On foundation models, ViTShapley and Gradient Attention Rollout often dominated, suggesting that transformer-aware explainers preserve the model’s token structure more faithfully under perturbation than gradient-based methods adapted from CNNs. Sanity consistently favored Grad-CAM which indicates that Grad-CAM explanations are highly sensitive to the learned parameters of the model. Sanity checks measure dependence on trained weights and not whether the highlighted features align with structures that matter to a pathologist.

This analysis reveals a broader limitation of using these metrics. They quantify explainer properties such as perturbation response, stability, or parameter sensitivity but do not directly capture medical relevance or pathologist usefulness. A feature attribution map can be highly faithful to the model while still highlighting regions that are not meaningful to a clinician. Conversely, a coarser map that aligns better with recognizable morphology may be more useful to a human user even if it does not maximize a perturbation-based score. Overall, the quantitative assessment shows that faithfulness, fidelity, robustness, and sanity measure distinct aspects of explanation quality and their choice and applicability depend on the application and user needs.

\subsection{Qualitative assessment reveals distinct spatial explanation patterns}

Representative explanation maps across datasets and backbones are shown in \textbf{Figure 2}. Qualitative results support the quantitative results and also help explain why different metrics favor different explainers. For the CNNs, IG produces fine-grained maps but also very noisy attribution maps. In BloodMNIST (\textbf{Figure 2a}) examples, IG overlays appear as noisy activations spread across the cell and surrounding background rather than one compact highlighted region. Similar visual explanations are seen in PathMNIST (\textbf{Figure 2b}) and PCam (\textbf{Figure 2c}). This behavior is consistent with IG being sensitive to small local pixel evidence which may explain why it outperforms Grad-CAM on deletion or insertion in some settings. Its granular explanation hurts robustness and visual interpretability because the resulting attribution maps are less spatially coherent.
In contrast, Grad-CAM consistently produces large, smooth, low-resolution attribution maps. In BloodMNIST (\textbf{Figure 2a}), the explanation maps often center over the cell body or nucleus region, while in PathMNIST and PCam (\textbf{Figures 2b--c}) they emphasize one or two dominant tissue regions rather than many small structures. This visual behavior is consistent with its strong robustness and sanity performance. Since Grad-CAM uses class-specific gradients and spatial activation maps, it favors coarse region-level evidence which makes the heatmaps stable and easy to interpret but they may also merge distinct structures into a single area.

On the foundation backbones, the qualitative behavior becomes more varied. Gradient Attention Rollout often produces multiple localized hotspots rather than single smooth region like Grad-CAM. In PathMNIST and PCam (\textbf{Figures 2b--c}), it highlights separated tissue areas, which is consistent with its strong fidelity on transformer models since tile-occlusion fidelity favors methods that distribute importance across multiple informative regions.

ViTShapley produces grid maps that reflect the tokenization of the transformer input (\textbf{Figures 2a--c}). While these maps look visually coarse and less natural than Grad-CAM, the visual coarseness does not mean poor explanation quality. ViTShapley is optimized to estimate additive patch contributions, so it can score well on faithfulness or robustness even when the attribution maps look less smooth. Thus, the explainer that looks best may not always perform best on the evaluation metric.

Overall, the qualitative analysis suggests that the explainers emphasize different notions of relevance. IG highlights fine local sensitivity, Grad-CAM highlights stable smooth regions. Gradient Attention Rollout preserved distributed token structure, and ViTShapley emphasized patch contribution. These visual differences explain why the metrics do not agree.

\begin{figure}[!ht]
\centering
\includegraphics[width=\linewidth]{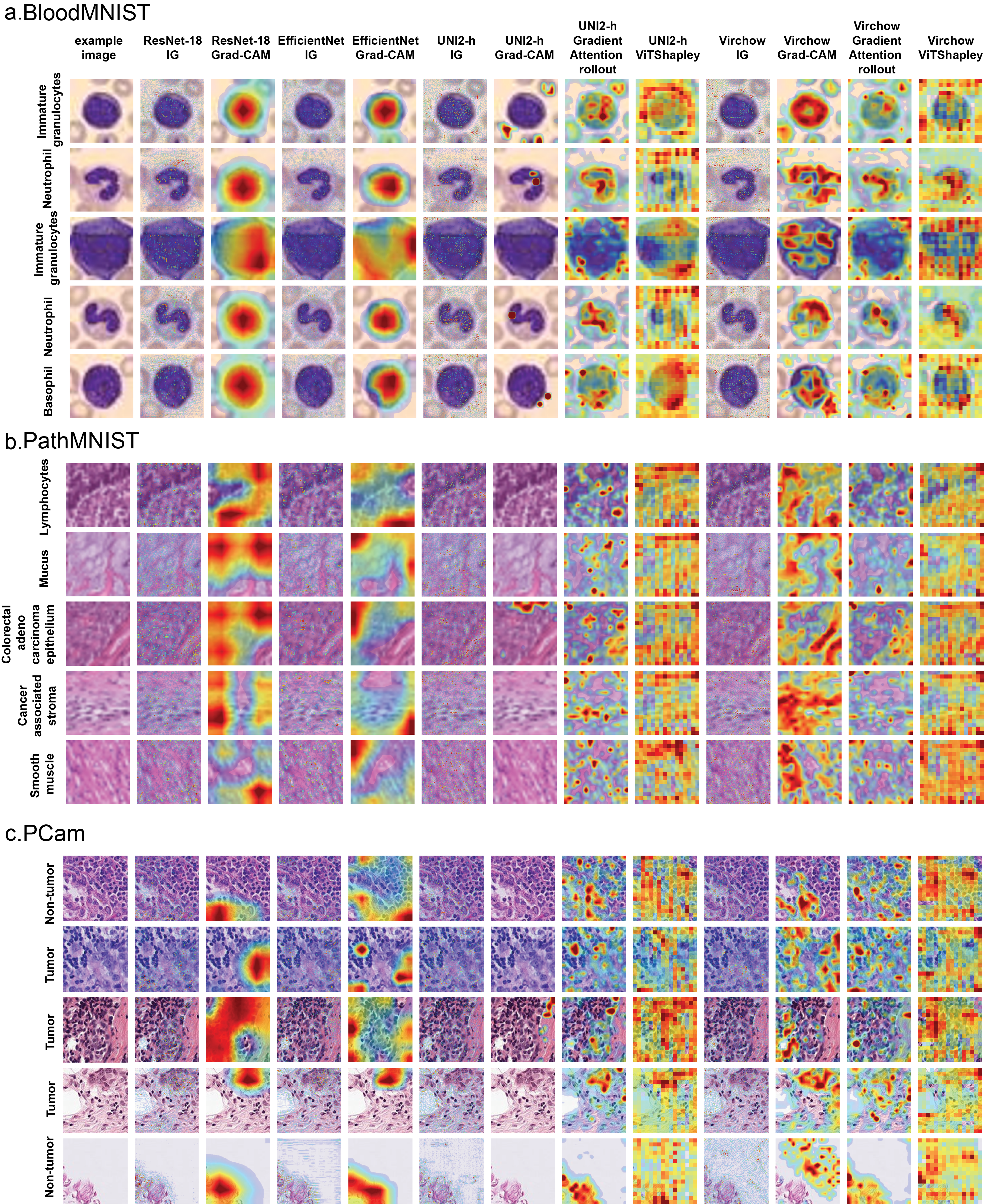}
\caption{Qualitative comparison of explanation maps across datasets and backbones. (a) BloodMNIST, (b) PathMNIST, (c) PCam.}
\label{fig:qualitative_comparison}
\end{figure}

\subsection{Computational trade-offs}

Mean evaluation runtime per image across three random seeds is reported in \textbf{Table 3}. Computational complexity introduces another layer of trade-off beyond explanation quality. As shown in \textbf{Table 3}, IG is consistently the most computationally expensive explainer, especially on foundation backbones. Grad-CAM has the best overall speed--quality trade-off. Gradient Attention Rollout and ViTShapley are moderate in evaluation-time cost and much cheaper than IG, although ViTShapley also carries an offline training cost that is not included in the comparison.

\begin{table}[t]
\centering
\scriptsize
\setlength{\tabcolsep}{2pt}
\renewcommand{\arraystretch}{0.95}
\begin{tabular}{llcccc}
\hline
\textbf{Backbone} & \textbf{Explainer} & \textbf{Faithfulness} & \textbf{Fidelity} & \textbf{Robustness} & \textbf{Sanity} \\
\hline
ResNet-18 & IG & 0.154 & 0.054 & 0.139 & 0.192 \\
ResNet-18 & Grad-CAM & 0.133 & 0.033 & 0.068 & 0.108 \\
EfficientNet-B0 & IG & 0.426 & 0.100 & 0.275 & 0.371 \\
EfficientNet-B0 & Grad-CAM & 0.398 & 0.070 & 0.198 & 0.247 \\
UNI2-h & IG & 4.543 & 3.703 & 9.891 & 12.450 \\
UNI2-h & Grad-CAM & 2.183 & 1.342 & 0.445 & 0.635 \\
UNI2-h & Gradient Attention Rollout & 2.202 & 1.363 & 0.524 & 0.754 \\
UNI2-h & ViTShapley & 2.474 & 1.530 & 0.624 & 0.840 \\
Virchow & IG & 4.349 & 3.608 & 9.862 & 12.412 \\
Virchow & Grad-CAM & 1.998 & 1.257 & 0.450 & 0.645 \\
Virchow & Gradient Attention Rollout & 2.015 & 1.287 & 0.531 & 0.779 \\
Virchow & ViTShapley & 2.010 & 1.273 & 0.511 & 0.720 \\
\hline
\end{tabular}
\caption{Mean evaluation runtime per image for each explainer and backbone averaged across three random seeds (0, 1, and 2).}
\label{tab:runtime}
\end{table}

\section{Discussion}

There is an increasing use of XAI in medical imaging to enhance trust in the model decisions for end users. Existing studies often report a single explainer with one or two metrics. Our results show that the same explainer can appear strong under one metric and weak under another and these disagreements become more pronounced when moving from CNNs to pathology foundation models. Thus, our analysis revealed that there is no universal best explainer across all datasets, backbones, and metrics. Grad-CAM is a strong general-purpose baseline for CNNs and sanity checks. ViTShapley is a strong transformer-specific method for faithfulness and robustness. Gradient Attention Rollout is particularly competitive for fidelity on transformer backbones. IG can perform well on faithfulness in CNNs but is not stable overall. Differences in explainer ranking are likely observed because different explainers are designed to optimize different properties. Thus, explainers should be selected based on the evaluation objective and the backbone family.

With increasing use of foundation models for medical imaging research along with the need for responsible and trustworthy AI, it is essential to analyze and report the explanation quality based on different metrics relevant to the task and in consideration of system and end-user requirements. Based on the analysis, we present practical guidelines which can enhance transparency and user trust in explanation quality. First, a single XAI metric should not be reported in isolation. Faithfulness, fidelity, robustness, and sanity are complementary rather than interchangeable. Depending on the application and user requirements, some metrics can be more important, but others should be provided for transparency, so that the users understand the tradeoffs when they use the method. Second, transformer-aware explainers should be included when evaluating pathology foundation models since we observed that explainer rankings were different across backbone families. Third, runtime analysis should accompany metric reporting, because marginal gain on one metric may not justify a large increase in computational cost for some applications with low latency requirements. Finally, clinical relevance may require further scrutiny, and these metrics do not directly capture medical relevance or pathologist utility. Thus, XAI methods designed by incorporating domain knowledge that generate explanations based on user requirements should be preferred.

This study has several limitations. It is based on tile-level benchmarks rather than whole-slide pathology workflows and hence the explanations may change in weakly supervised slide-level settings. The evaluation uses a stratified subset of 300 images per dataset which enables fair comparison across datasets and explainers but may miss rare failure cases. There is no ground truth annotation used for evaluation. In future, the analysis can be extended from benchmark tiles to whole-slide pathology tasks. Incorporating expert annotation or pathologist evaluation will enable comparison of XAI evaluation and explanation quality with human interpretability. Another promising direction for future study is to use a combination of metrics to check if they provide stable explainer ranking. Future work should also test whether the quantitatively strongest explainers also enable hidden bias discovery, improve human trust, and enhance human-AI collaboration for better interpretability. While the general-purpose models provide a way to compare different explainers, they are not designed considering medical domain knowledge and hence have limitations for providing clinically relevant explanations and evaluations. Future research should focus on developing XAI methods and evaluation metrics that incorporate relevant domain knowledge which will further enhance their real-world adoption.

\section{Data and Code Availability}

BloodMNIST, PathMNIST, and PCam are publicly available benchmark datasets. Code is available on GitHub at \url{https://github.com/asbudhkar/xai-pathology-eval}. 


{
    \small
    \bibliographystyle{ieeenat_fullname}
    \bibliography{main}
}

\end{document}